\documentclass{l4dc2027}

\title[Symmetries for Learning Quadrotor Dynamics]{Exploiting Continuous and Morphological Symmetries\\ for Learning Quadrotor Dynamics}
\usepackage{times}
\usepackage{booktabs,multirow,makecell}
\usepackage{xcolor,colortbl}
\AtBeginDocument{%
  \setlength{\abovedisplayskip}{6pt plus 2pt minus 2pt}%
  \setlength{\belowdisplayskip}{6pt plus 2pt minus 2pt}%
  \setlength{\abovedisplayshortskip}{0pt plus 2pt}%
  \setlength{\belowdisplayshortskip}{4pt plus 2pt minus 2pt}%
}
\newcommand{\sd}[1]{{\scriptstyle\,\pm #1}}

\newif\ifproposedchanges
\proposedchangesfalse

\newcommand{\phiact}[2]{%
  \ifproposedchanges\textcolor{blue}{\phi_{#1}\!\left(#2\right)}%
  \else\phi_{#1}\!\left(#2\right)\fi}
\newcommand{\rhoact}[2]{%
  \ifproposedchanges\textcolor{blue}{\rho_{#1}\!\left(#2\right)}%
  \else\rho_{#1}\!\left(#2\right)\fi}

\coltauthor{\Name{Antony Silvetti-Schmitt} \Email{jns6@gatech.edu}\\
 \Name{Yiran Luo} \Email{yluo432@gatech.edu}\\
 \Name{Frank Dellaert} \Email{frank.dellaert@cc.gatech.edu}\\
 \addr Georgia Institute of Technology, Atlanta, GA, USA}

\makeatletter
\g@addto@macro\ps@jmlrtps{%
  \let\@oddhead\@empty
  \let\@evenhead\@empty
}
\makeatother

\begin{document}

\maketitle

\begin{abstract}

Data-driven methods have seen an explosion in popularity for learning the dynamics of
real robots, but require an abundance of carefully balanced training data which is often
unavailable in practice. Symmetries, both continuous and morphological, offer a powerful
prior. We apply continuous spatial and discrete morphological symmetries
  together to learned quadrotor forward dynamics.
  Using established quotient reduction and finite-group averaging on a public real-flight
  benchmark, we reduce attitude error by up to 37\% relative to the unconstrained learned
  baseline, and validate the approach on a real ground robot. 
  We release our code and ground-robot dataset.
\end{abstract}


\section{Introduction}





Learning accurate dynamics models is central to planning, control and simulation in robotics. Analytical physics models are accurate over short horizons, but their errors accumulate over longer ones as unmodeled effects, such as aerodynamic drag or differences between individual robots, add up.  Data-driven methods, which learn the underlying dynamics from data, have seen an explosion in recent years \citep{Bauersfeld21rss_neurobem, Chee22ral_knode, Saviolo22ral_pitcn, Xu25corl_nerd} as advances in machine learning, compute, and public datasets \citep{Busetto26cep_nanodrone, Ullah26arxiv_nanobench} have made it possible to train and deploy learned models on real robots.  For planning and control, learned models must remain accurate over long multi-step rollouts, and must be learned from the limited data real robots can provide.


While data-driven methods are promising, they are often sensitive to imbalance and small biases in the training data.  More data is one answer, but on real robots clean training data is expensive, time consuming, and hard to collect in a balanced manner.  An alternative is to leverage the geometric structure the robot and its dynamics are known to have. Gray-box models embed physical priors such as Lagrangian or Hamiltonian structure \citep{Duong21rss_hamiltonian, jaquier2025_riemannianframeworklearningreducedorder}, but rely on an energy-based description that real robots under drag, actuator limits, and inner control loops often lack.  Symmetry is a prior that requires no such description.

A robot's dynamics are often invariant to group actions that translate and rotate the robot.  Geometric mechanics has long exploited such continuous symmetries to reduce the dynamics to a smaller state space \citep{Marsden99springer_mechanics, Holm98aim_euler}. Learned simulators adopt this, working in the body frame \citep{SanchezGonzalez20icml_gns, Xu25corl_nerd}, and quadrotor controllers exploit it through equivariant policies and model predictive control \citep{Yu23acc_equivariant, Pagnini26lcsys_eqmpc}.  Yet many recent learned dynamics models, including several for quadrotors, are still trained on the full world state \citep{Busetto26cep_nanodrone, Ullah26arxiv_nanobench, Chee22ral_knode}, while others remove position but keep heading \citep{Saviolo22ral_pitcn, Wang26tog_motionbricks}. 

\begin{figure}[t]
\centering
\includegraphics[width=0.65\linewidth]{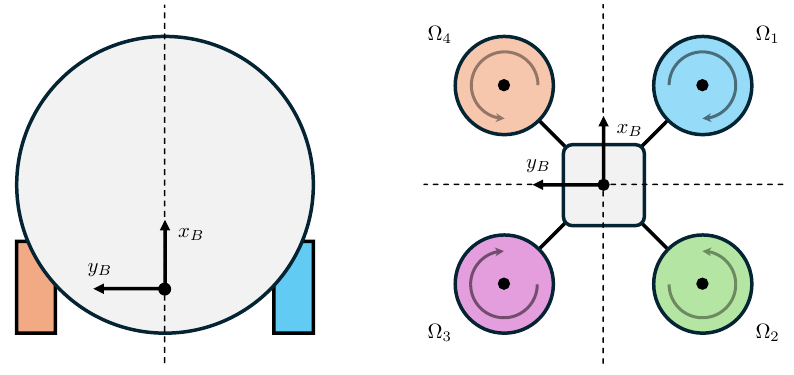}
\caption{Mirror symmetries of the differential-drive robot (left) and the
quadrotor (right). Dashed lines show the mirror planes, and $x_B$, $y_B$ the body frame axes.}

\label{fig:mirrors}
\end{figure}

Finally, robots often exhibit discrete morphological symmetries of the body. Legged robots, quadrotors, fixed-wing aircraft, and differential-drive robots, for example, are all (approximately) mirror symmetric (Fig.~\ref{fig:mirrors}).  \citet{OrdonezApraez23rss_discrete} pioneered the formalization of these symmetries for robotics, and building them into learned models has shown strong results for legged robots \citep{OrdonezApraez23rss_discrete, Lee23icra_sample, Xie25l4dc_mshgnn}. \citet{Kim25iccas_se2morph} combine continuous $SE(2)$ and morphological symmetries in learned one-step mobile-robot dynamics and evaluate in simulation.  

There are several ways to incorporate a symmetry into a learned model. Equivariant architectures constrain every layer to respect the group
\citep{Cohen16icml_group}, as in the equivariant layers and symmetry-aware graph networks used for legged robots above, but they require designing the network around the symmetry. Data augmentation is simpler, but only encourages symmetry rather than guaranteeing it \citep{Chen20jmlr_augmentation}. Canonicalization \citep{Kaba23icml_canonicalization} and group averaging \citep{Yarotsky21constructive_invariant} sit in the middle. They make an unconstrained network exactly invariant or equivariant by transforming its inputs and outputs, leaving the network itself unchanged. Because real robots are only ever approximately symmetric, whether exact enforcement helps or hurts is an empirical question \citep{Wang22icml_approximate}.

Building on this prior work, we study the joint application of both symmetries to learned quadrotor forward dynamics on real flight data. For continuous symmetries, we reduce to the quotient, so the network sees only body-frame quantities and cannot depend on where the robot is or which way it faces. For morphological symmetries, we average an unconstrained network over the robot's mirror group, making it exactly equivariant. Averaging wraps any existing model in a few lines of code at the cost of one forward pass per mirror, batched in parallel.

Our contributions are:
  (a) { To our knowledge, the first application of continuous spatial and discrete morphological symmetries together to learned quadrotor forward dynamics, using established quotient reduction and finite-group averaging.}
  (b) {On the public real-data quadrotor benchmark, exact symmetry reduces attitude error by up to 37\% relative to the unconstrained learned baseline, with comparisons against data augmentation and world-frame models.}
  (c) {We release our code and a real-world ground-robot dataset with commanded inputs, wheel encoders, and motion-capture ground truth.}

\section{Background}
\label{sec:background}

\paragraph{Symmetries of controlled dynamics and equivariance.} Consider a robot with state $\mathbf x_k\in\mathcal X$ and control input $\mathbf u_k\in\mathcal U$, where $\mathcal X$ is a Lie group, evolving according to the discrete-time transition
\begin{equation}
  \mathbf x_{k+1}=F(\mathbf x_k,\mathbf u_k).
  \label{eq:standard-transition}
\end{equation}

Let $G$ act on the state and control spaces through $\phi_g:\mathcal X\to\mathcal X$ and $\rho_g:\mathcal U\to\mathcal U$, respectively. Following \citet[Def.~2]{Sonmez24arxiv_asymmetric}, the controlled dynamics have a symmetry when the transition map $F$ is $G$-equivariant:
\begin{equation}
  F\big(\phiact{g}{\mathbf x},\rhoact{g}{\mathbf u}\big)
  =\phiact{g}{F(\mathbf x,\mathbf u)},\quad \forall g\in G.
  \label{eq:transition-equivariance}
\end{equation}
Given a trajectory $(\mathbf x_k,\mathbf u_k)$, the transformed states and controls $(\mathbf x'_k,\mathbf u'_k)=(\phiact{g}{\mathbf x_k},\rhoact{g}{\mathbf u_k})$ also satisfy $\mathbf x'_{k+1}=F(\mathbf x'_k,\mathbf u'_k)$ \citep{Sonmez24arxiv_asymmetric}. We consider both continuous spatial symmetries and discrete morphological symmetries.

\paragraph{Spatial symmetries.} A robot's local dynamics often do not depend on its absolute position or certain components of its orientation. This reflects the principle that the same physical laws hold in different reference frames. Transformations between these frames are described by \emph{kinematical groups}, including the Galilean group $\mathrm{Gal}(3)$ of Newtonian mechanics \citep{bacry68jmp_kinematics}. We focus on its spatial rigid-motion subgroup $SE(3)$, whose symmetries have been exploited in learned dynamics and control \citep{Zhao23iclrw_frame}. Here the spatial action comes from a subgroup $H\subseteq SE(3)$; its actions on suitable body-frame quantities can be trivial, allowing invariant representations of local dynamics \citep{Xu25corl_nerd}.

\paragraph{Quotient factorization.} When a spatial symmetry leaves the output unchanged, invariant functions can be represented using reduced state coordinates. Let $H$ act on $\mathcal X$, with orbit projection $\pi_H:\mathcal X\to H\backslash\mathcal X$ defined by
\[
  \pi_H(\mathbf x)=[\mathbf x]_H=\{\phiact{h}{\mathbf x}:h\in H\}.
\]
When $H$ acts trivially on controls, an invariant function $q$ is constant on each orbit: $q(\phiact{h}{\mathbf x},\mathbf u)=q(\mathbf x,\mathbf u)$ for all $h\in H$. We can therefore define $\bar q([\mathbf x]_H,\mathbf u)=q(\mathbf x,\mathbf u)$, giving the factorization
\begin{equation}
  q(\mathbf x,\mathbf u)=\bar q\big(\pi_H(\mathbf x),\mathbf u\big).
  \label{eq:review-quotient-factorization}
\end{equation}
Thus, an invariant function can be defined on the quotient without losing information relevant to its output. This motivates invariant state features, following symmetry reduction \citep{Marsden99springer_mechanics,Holm98aim_euler,Sonmez24arxiv_asymmetric}. Alternatively, learned canonicalization selects representatives of the orbits \citep{Kaba23icml_canonicalization}.

\paragraph{Morphological symmetries.} Another source of symmetry in the dynamics lies in the robot's physical structure. Replicated kinematic components and symmetric mass distributions can admit transformations, such as reflections or exchanges of corresponding components, that preserve its dynamics. Such transformations form a \emph{morphological symmetry group} $K$, often finite. \citet{OrdonezApraez23rss_discrete} formalize these symmetries through the robot's mechanical structure, including Lagrangian invariance and symmetry-compatible applied forces. Unlike spatial reference-frame transformations, morphological symmetries generally act nontrivially on body-fixed quantities, reversing angular directions or permuting actuator inputs. Functions predicting such quantities must transform their outputs accordingly.

\paragraph{Finite-group averaging.} For a finite morphological symmetry group $K$, equivariance of a vector-valued function can be enforced by the classical Reynolds averaging operator \citep{DerksenKemper15springer_invariant,Yarotsky21constructive_invariant}. Let $K$ act on states and controls through $\phi_k$ and $\rho_k$, with a linear output action $\sigma_k$ on a function $q$. Define
\begin{equation}
  (\mathcal A_Kq)(\mathbf x,\mathbf u)
  =\frac{1}{|K|}\sum_{k\in K}\sigma_{k^{-1}}\!\left(q\big(\phiact{k}{\mathbf x},\rhoact{k}{\mathbf u}\big)\right).
  \label{eq:review-group-average}
\end{equation}
The resulting function is equivariant:
\begin{equation}
  (\mathcal A_Kq)\big(\phiact{j}{\mathbf x},\rhoact{j}{\mathbf u}\big)
  =\sigma_j\big((\mathcal A_Kq)(\mathbf x,\mathbf u)\big),\quad \forall j\in K.
  \label{eq:review-average-equivariance}
\end{equation}
Thus, averaging over the group enforces exact equivariance for any $q$.

\section{Approach}

\subsection{Learned Dynamics and Symmetry Actions}

Our goal is to learn the discrete-time dynamics
\begin{equation}
  \hat{\mathbf x}_{k+1}=F_\theta(\hat{\mathbf x}_k,\mathbf u_k),
  \qquad F_\theta:\mathcal X\times\mathcal U\to\mathcal X.
  \label{eq:update}
\end{equation}
Rather than predicting the successor state directly, we parameterize $F_\theta$ using a neural network $f_\theta:\mathcal X\times\mathcal U\to\mathcal V$, where $\mathcal V\simeq\mathbb R^{\dim\mathcal X}$ is a vector space of local tangent coordinates. These coordinates represent local state variations in a chosen frame. If available, it is advantageous to correct an analytical reference predictor $P$ instead, using
\begin{equation}
  F_\theta(\mathbf x,\mathbf u)
  =P(\mathbf x,\mathbf u)\oplus f_\theta(\mathbf x,\mathbf u).
  \label{eq:reference-update}
\end{equation}
Here $\oplus$ is shorthand for the local update specified below. For a standard right Lie-group update, $\mathbf y\oplus\boldsymbol\xi=\mathbf y\operatorname{Exp}(\boldsymbol\xi)$ \citep{Sola18arxiv_micro}.

We seek to make $F_\theta$ satisfy the equivariance condition \eqref{eq:transition-equivariance}. To this end, we impose equivariance on $f_\theta$ under an action $\sigma_g:\mathcal V\to\mathcal V$ on its local tangent coordinates:
\begin{equation}
  f_\theta\big(\phiact{g}{\mathbf x},\rhoact{g}{\mathbf u}\big)
  =\sigma_g\big(f_\theta(\mathbf x,\mathbf u)\big),\quad \forall g\in G.
  \label{eq:correction-equivariance}
\end{equation}
We enforce this constraint using quotient-state features for continuous spatial symmetries and finite-group averaging for discrete morphological symmetries. We assume that $P$ satisfies \eqref{eq:transition-equivariance}. Since the local update $\oplus$ preserves these symmetries, the complete learned transition $F_\theta$ is then equivariant.

\subsection{Continuous Spatial Symmetries}
\label{sec:reduce}

For each robot, we select a group of spatial symmetries $H\subseteq SE(3)$ with state action $\phi_h$. The actions on body-frame controls and local tangent coordinates are trivial, $\rho_h(\mathbf u)=\mathbf u$ and $\sigma_h(\boldsymbol\xi)=\boldsymbol\xi$. Thus, \eqref{eq:correction-equivariance} reduces to invariance:
\begin{equation}
  f_\theta\big(\phiact{h}{\mathbf x},\mathbf u\big)=f_\theta(\mathbf x,\mathbf u),\quad\forall h\in H.
  \label{eq:invariance}
\end{equation}
Following the quotient factorization \eqref{eq:review-quotient-factorization}, we construct invariant state features representing $\pi_H(\mathbf x)$ and parameterize
\begin{equation}
  f_\theta(\mathbf x,\mathbf u)=\bar f_\theta\big(\pi_H(\mathbf x),\mathbf u\big).
  \label{eq:reduced-correction}
\end{equation}
The network operates on the reduced state, while the full state is retained for prediction.

\subsection{Discrete Morphological Symmetries}
\label{sec:enforce}

For each robot, we select a finite morphological symmetry group $K$, acting on states and controls through $\phi_k$ and $\rho_k$. Its action $\sigma_k$ on local tangent coordinates $\mathcal V$ is generally nontrivial, so we require $f_\theta$ to be $K$-equivariant:
\begin{equation}
  f_\theta\big(\phiact{k}{\mathbf x},\rhoact{k}{\mathbf u}\big)
  =\sigma_k\big(f_\theta(\mathbf x,\mathbf u)\big),\quad\forall k\in K.
  \label{eq:morph-equivariance}
\end{equation}
The morphological actions preserve spatial symmetry orbits in our applications, inducing actions $\bar\phi_k$ on the quotient $Q_H=H\backslash\mathcal X$. Writing $\bar{\mathbf x}=\pi_H(\mathbf x)$, we apply the finite-group average \eqref{eq:review-group-average} to an unconstrained network $h_\theta$:
\begin{equation}
  \bar f_\theta(\bar{\mathbf x},\mathbf u)
  =\frac{1}{|K|}\sum_{k\in K}\sigma_{k^{-1}}\!\left(h_\theta\big(\bar\phi_k(\bar{\mathbf x}),\rhoact{k}{\mathbf u}\big)\right).
  \label{eq:averaging}
\end{equation}
This enforces exact equivariance and requires $|K|$ network evaluations.

\subsection{Robot-Specific Symmetry Actions}
\label{sec:robot-actions}

We instantiate the learned dynamics $F_\theta$ on a differential-drive robot and a quadrotor, specifying their state spaces, update rules, and spatial and morphological group actions.

\subsubsection{Differential-Drive Ground Robot}
\label{sec:ground-actions}

We consider a two-wheeled differential-drive robot controlled by commanded forward and angular velocities. Its state, control, and network output are
\begin{equation}
  \begin{aligned}
  \mathbf x&=(T,v,\omega)\in\mathcal X=SE(2)\times\mathbb R^2,\\
  \mathbf u&=(v_c,\omega_c)\in\mathcal U=\mathbb R^2,\\
  \boldsymbol\xi&=f_\theta(\mathbf x,\mathbf u)
  =(\xi_x,\xi_y,\xi_\theta,\xi_v,\xi_\omega)\in\mathcal V=\mathbb R^5.
  \end{aligned}
\end{equation}
Here $T$ is the planar pose, $v,\omega$ are body-frame velocities, and $v_c,\omega_c$ are commanded forward and angular velocities, not measured wheel speeds. With the trivial reference $P(\mathbf x,\mathbf u)=\mathbf x$, the learned transition uses the product-group exponential:
\begin{equation}
  \begin{aligned}
  F_\theta(\mathbf x,\mathbf u)
  &=\mathbf x\oplus\boldsymbol\xi=\mathbf x\operatorname{Exp}_{\mathcal X}(\boldsymbol\xi)\\
  &=\big(T\operatorname{Exp}_{SE(2)}(\xi_x,\xi_y,\xi_\theta),\;v+\xi_v,\;\omega+\xi_\omega\big).
  \end{aligned}
  \label{eq:ground-correction}
\end{equation}

\paragraph{Continuous spatial symmetry.} Under homogeneous planar dynamics, $H=SE(2)$ acts as
\begin{equation}
  \phiact{h}{(T,v,\omega)}=(hT,v,\omega),\qquad h\in H.
\end{equation}
The quotient is represented by $\pi_H(\mathbf x)=(v,\omega)$, giving network input $(v,\omega,v_c,\omega_c)$.

\paragraph{Discrete morphological symmetry.} Left--right reflection exchanges the wheels and generates $K=\mathbb Z_2=\{e,k\}$. With $J=\operatorname{diag}(1,-1,1)$ denoting reflection about the longitudinal axis, the nontrivial element acts as
\begin{equation}
  \begin{alignedat}{2}
  \phiact{k}{(T,v,\omega)}&=(JTJ,v,-\omega),&\qquad \rhoact{k}{(v_c,\omega_c)}&=(v_c,-\omega_c),\\
  \bar\phi_k(v,\omega)&=(v,-\omega),&\qquad \sigma_k(\boldsymbol\xi)&=(\xi_x,-\xi_y,-\xi_\theta,\xi_v,-\xi_\omega).
  \end{alignedat}
  \label{eq:ground-mirror}
\end{equation}
Here $\bar\phi_k$ acts on the reduced state; conjugation by $J$ gives the reflected pose within $SE(2)$. When $\omega=\omega_c=0$, equivariance forces $\xi_y=\xi_\theta=\xi_\omega=0$, yielding straight predicted motion under a straight command. Averaging over $K$ requires two network evaluations.

\subsubsection{Quadrotor}
\label{sec:quadrotor-actions}

We consider a four-rotor aerial robot with attitude $R\in SO(3)$, position $\mathbf p$, world-frame velocity $\mathbf v$, and body angular velocity $\boldsymbol\omega$. Its state, control, and network output are
\begin{equation}
  \begin{aligned}
  \mathbf x&=(R,\mathbf p,\mathbf v,\boldsymbol\omega)\in\mathcal X=SE_2(3)\times\mathbb R^3,\\
  \mathbf u&=\boldsymbol\Omega=(\Omega_1,\ldots,\Omega_4)\in\mathcal U\subseteq\mathbb R^4,\\
  \boldsymbol\xi&=f_\theta(\mathbf x,\mathbf u)
  =(\boldsymbol\xi_p,\boldsymbol\xi_v,\boldsymbol\xi_\theta,\boldsymbol\xi_\omega)\in\mathcal V=\mathbb R^{12}.
  \end{aligned}
\end{equation}
Here $R$ maps body-frame vectors to world coordinates, and $SE_2(3)$ is the extended pose--velocity Lie group. 
For the reference predictor $P$, we use the rigid-body model of \citet{Busetto26cep_nanodrone}, with zero angular acceleration. Since its position and velocity predictions are expressed in the world frame, while the network outputs local tangent coordinates, we apply a component-wise correction rather than a single right Lie-group update. Writing $P(\mathbf x,\mathbf u)=(\tilde R,\tilde{\mathbf p},\tilde{\mathbf v},\tilde{\boldsymbol\omega})$, the learned transition $F_\theta(\mathbf x,\mathbf u)=(R^+,\mathbf p^+,\mathbf v^+,\boldsymbol\omega^+)$ is

\begin{equation}
  \begin{alignedat}{2}
  R^+&=\tilde R\operatorname{Exp}_{SO(3)}(\boldsymbol\xi_\theta),&\qquad \boldsymbol\omega^+&=\tilde{\boldsymbol\omega}+\boldsymbol\xi_\omega,\\
  \mathbf p^+&=\tilde{\mathbf p}+R\boldsymbol\xi_p,&\qquad \mathbf v^+&=\tilde{\mathbf v}+R\boldsymbol\xi_v.
  \end{alignedat}
  \label{eq:quadrotor-correction}
\end{equation}
We have verified that both the analytical predictor $P$ and the component-wise update respect the specified spatial and morphological symmetry actions, ensuring equivariance of $F_\theta$ whenever $f_\theta$ satisfies \eqref{eq:correction-equivariance}.

\paragraph{Continuous spatial symmetry.} Gravity restricts spatial symmetry to translations and rotations about the world vertical unit vector $\mathbf e_z$:
\begin{equation}
  H=\{(Q,\mathbf t)\in SE(3):Q\mathbf e_z=\mathbf e_z\}\cong SE(2)\times\mathbb R.
\end{equation}
The state action is
\begin{equation}
  \phiact{(Q,\mathbf t)}{(R,\mathbf p,\mathbf v,\boldsymbol\omega)}
  =(QR,Q\mathbf p+\mathbf t,Q\mathbf v,\boldsymbol\omega).
  \label{eq:quadrotor-spatial-action}
\end{equation}
The quotient is represented by the vertical direction and velocity expressed in the body frame, together with body angular velocity:
\begin{equation}
  \pi_H(\mathbf x)=(R^\top\mathbf e_z,R^\top\mathbf v,\boldsymbol\omega).
  \label{eq:quadrotor-quotient}
\end{equation}
These features are invariant under translation and yaw, giving network input $(R^\top\mathbf e_z,R^\top\mathbf v,\boldsymbol\omega,\boldsymbol\Omega)$ without global position or heading.

\paragraph{Discrete morphological symmetry.} Left--right and front--back reflections generate
\[
  K=\{\operatorname{diag}(\pm1,\pm1,1)\}\cong\mathbb Z_2\times\mathbb Z_2.
\]
For $k\in K$, define $A_k=(\det k)k$; polar vectors transform by $k$ and axial vectors by $A_k$. The actions on the full state and tangent coordinates are
\begin{equation}
  \begin{aligned}
  \phiact{k}{(R,\mathbf p,\mathbf v,\boldsymbol\omega)}
  &=(kRk^\top,k\mathbf p,k\mathbf v,A_k\boldsymbol\omega),\\
  \sigma_k(\boldsymbol\xi)
  &=(k\boldsymbol\xi_p,k\boldsymbol\xi_v,A_k\boldsymbol\xi_\theta,A_k\boldsymbol\xi_\omega).
  \end{aligned}
  \label{eq:quadrotor-morph-action}
\end{equation}
On the reduced state, the induced action is
\begin{equation}
  \bar\phi_k(R^\top\mathbf e_z,R^\top\mathbf v,\boldsymbol\omega)
  =(kR^\top\mathbf e_z,kR^\top\mathbf v,A_k\boldsymbol\omega).
  \label{eq:quadrotor-reduced-morph}
\end{equation}



The rotors are numbered front-right, back-right, back-left, and front-left (Fig.~\ref{fig:mirrors}). The left--right generator $k_{\mathrm{LR}}=\operatorname{diag}(1,-1,1)$ maps $\boldsymbol\Omega$ to $(\Omega_4,\Omega_3,\Omega_2,\Omega_1)$, while the front--back generator $k_{\mathrm{FB}}=\operatorname{diag}(-1,1,1)$ maps it to $(\Omega_2,\Omega_1,\Omega_4,\Omega_3)$. These permutations exchange opposite-spin rotors without reversing their speed magnitudes.

\section{Experiments}
\label{sec:experiments}

\subsection{Validation on a Ground Robot}

\begin{figure}[ht]
\centering
\includegraphics[width=\linewidth]{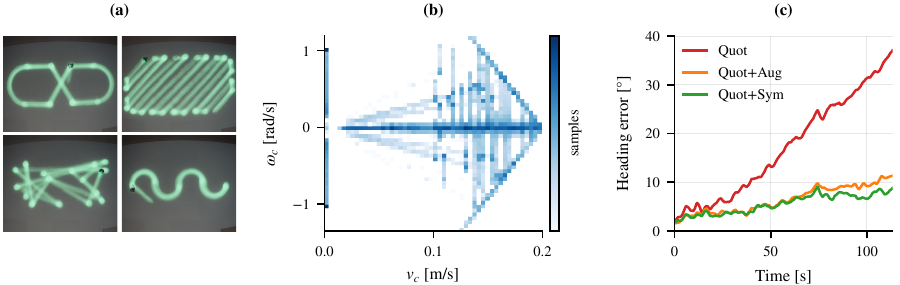}
\caption{\textbf{(a)} Long-exposure images of held-out test trajectories.
\textbf{(b)} The dataset's distribution of commanded velocities. \textbf{(c)} Heading error of open-loop rollouts over each held-out
log, mean over logs and 5 seeds. Without symmetry, heading error grows
steadily. Augmentation and exact symmetry both reduce this, and exact
symmetry stays lowest.}
\label{fig:ground}
\end{figure}

\label{sec:ground}
We first validate our approach on a simple differential-drive
robot in Georgia Tech's Robotarium \citep{Wilson20csm_robotarium}. The
dataset comprises 13 trajectories from a single robot, 34 minutes in total,
with commanded velocities as control inputs and balanced turn directions.
Four trajectories (Fig.~\ref{fig:ground}a) are used for testing, and the
last 25\% of each training trajectory is used for validation. All models use
the same three-layer MLP of about 2{,}500 parameters, trained on 10\,s
rollouts. Full-State learns on the global, unreduced coordinates, while
Quot, Quot+Aug, and Quot+Sym learn on the reduced state
(Section~\ref{sec:reduce}). Quot+Aug trains on every trajectory together
with its mirror image, and Quot+Sym averages over the mirror group
(Section~\ref{sec:enforce}). Without mirror symmetry, the unconstrained
models learn a small turning bias that accumulates into heading drift
(Fig.~\ref{fig:ground}c), and at long horizons they are worse in heading
than simply integrating the commands (Table~\ref{tab:ground}). Exact
symmetry forces a straight prediction under a straight command and reduces
90\,s heading error by 84\%, with much lower variation across seeds than
augmentation. These real-world differential-drive results corroborate
the simulation findings of \citet{Kim25iccas_se2morph} and
additionally demonstrate reduced long-horizon drift. The different
experimental settings do not support a direct numerical comparison.

\subsection{Quadrotor: Public Benchmark}

\paragraph{Setup.} We evaluate on the IDSIA nano-drone benchmark
\citep{Busetto26cep_nanodrone}, which provides an official train/test split
and evaluation protocol. Following the split, the Square, Random, and Chirp
trajectories are used for training, and the three Melon runs are held out
for testing. The benchmark provides a strong analytic baseline, a
rigid-body model with fitted thrust and drag coefficients, and several
learned models, of which the hybrid Physics+Residual model is the strongest
overall. It is an unconstrained MLP of about 18{,}000 parameters that takes
the world-frame state and predicts a correction on top of the analytic
step. We use it as our learned baseline, denoted Full-State, and adopt its training setup
unchanged for all of our models: the same architecture, loss (a weighted
multi-step MSE over 50-step rollouts), optimizer, and training budget of 20
epochs. Retrained under this setup over 5 seeds, the baseline's errors
closely match the published ones.

We train three variants, all of which keep the analytic step and the
baseline's network architecture, so they differ from Full-State only in
what the network sees and how its output is applied. Quot replaces the
world-frame inputs with the reduced state of Section~\ref{sec:reduce}.
Quot+Sym additionally enforces the body's
$\mathbb{Z}_2 \times \mathbb{Z}_2$ mirror symmetry by group averaging
(Section~\ref{sec:enforce}). To compare exact enforcement with encouraging
symmetry through data, Quot+Aug uses the same unconstrained network as
Quot but trains on every trajectory together with its three mirror images,
for the same number of gradient steps.

\begin{table}[t]
\centering
\caption{Open-loop prediction error on the held-out ground-robot logs: MAE
of the Euclidean position error and the wrapped heading error at horizons
of 10, 30, and 90\,s, averaged over all start windows. Mean $\pm$ std
over 5 seeds. Physics integrates the commanded velocities directly. Among
learned models, the best is in \textbf{bold} and the second best
\underline{underlined}.}
\label{tab:ground}
\footnotesize
\setlength{\tabcolsep}{4pt}
\begin{tabular}{ll c c c c c}
\toprule
 & & \textit{Reference} & \multicolumn{4}{c}{\textit{Learned models}} \\
\cmidrule(lr){3-3}\cmidrule(lr){4-7}
 & Horizon & Physics & Full-State & Quot & Quot+Aug & Quot+Sym \\
\midrule
\multirow{3}{*}{$\mathbf{p}$ [mm]}
 & 10\,s & $92.4$ & $48\sd{6}$    & $28\sd{2}$    & $\underline{21.5}\sd{0.9}$ & $\mathbf{21.3}\sd{1.6}$ \\
 & 30\,s & $237$  & $151\sd{22}$  & $111\sd{53}$  & $\underline{61}\sd{5}$     & $\mathbf{59}\sd{6}$ \\
 & 90\,s & $578$  & $527\sd{185}$ & $403\sd{363}$ & $\underline{177}\sd{13}$   & $\mathbf{153}\sd{31}$ \\
\midrule
\multirow{3}{*}{$\theta$ [$^\circ$]}
 & 10\,s & $7.73$ & $4.94\sd{0.60}$ & $3.02\sd{0.23}$ & $\underline{2.13}\sd{0.18}$ & $\mathbf{1.86}\sd{0.11}$ \\
 & 30\,s & $9.81$ & $10.4\sd{2.6}$  & $7.84\sd{5.87}$ & $\underline{3.60}\sd{0.37}$ & $\mathbf{3.23}\sd{0.31}$ \\
 & 90\,s & $13.9$ & $32.1\sd{11.6}$ & $31.4\sd{42.6}$ & $\underline{7.30}\sd{2.38}$ & $\mathbf{5.07}\sd{0.50}$ \\
\bottomrule
\end{tabular}
\end{table}

\begin{table}[t]
\centering
\caption{Test MAE on the Melon trajectories at horizons $h = 1, 10, 50$
steps (10\,ms each). The analytic physics model is shown for reference; it
sets $\dot{\boldsymbol{\omega}} = 0$. All learned models correct the analytic physics step and are
trained with the same setup for 20 epochs; mean $\pm$ std over 5 seeds. Among learned models, the best is in \textbf{bold} and the second best \underline{underlined}.  $\Delta$: change in error of Quot+Sym relative to Full-State.}
\label{tab:quad_mae}
\footnotesize
\setlength{\tabcolsep}{3.5pt}
\begin{tabular}{ll c c c c c r}
\toprule
 & & \textit{Reference} & \multicolumn{4}{c}{\textit{Learned models}} & \\
\cmidrule(lr){3-3}\cmidrule(lr){4-7}
 & $h$ & Physics & Full-State & Quot & Quot+Aug & Quot+Sym & $\Delta$ \\
\midrule
\multirow{3}{*}{$\mathbf{p}$ [mm]}
 & 1  & $1.28$ & $1.62\sd{0.08}$ & $1.64\sd{0.06}$ & $\underline{1.53}\sd{0.05}$ & $\mathbf{1.45}\sd{0.03}$ & $-$10\% \\
 & 10 & $11.9$ & $15.2\sd{0.9}$ & $15.0\sd{0.5}$ & $\underline{13.9}\sd{0.6}$ & $\mathbf{13.8}\sd{0.4}$ & $-$9\% \\
 & 50 & $124$  & $107\sd{2}$ & $\underline{103}\sd{7}$ & $\mathbf{94}\sd{7}$ & $106\sd{6}$ & $-$1\% \\
\midrule
\multirow{3}{*}{$\mathbf{R}$ [$^\circ$]}
 & 1  & $0.061$ & $\underline{0.120}\sd{0.009}$ & $0.164\sd{0.029}$ & $0.148\sd{0.020}$ & $\mathbf{0.085}\sd{0.008}$ & $-$29\% \\
 & 10 & $1.17$  & $1.87\sd{0.08}$ & $1.99\sd{0.25}$ & $\underline{1.83}\sd{0.19}$ & $\mathbf{1.18}\sd{0.06}$ & $-$37\% \\
 & 50 & $14.4$  & $13.4\sd{0.2}$ & $12.4\sd{0.8}$ & $\underline{11.5}\sd{0.6}$ & $\mathbf{8.9}\sd{0.5}$ & $-$33\% \\
\midrule
\multirow{3}{*}{$\mathbf{v}$ [mm/s]}
 & 1  & $8.00$ & $8.66\sd{0.21}$ & $8.85\sd{0.29}$ & $\mathbf{8.12}\sd{0.19}$ & $\underline{8.43}\sd{0.13}$ & $-$3\% \\
 & 10 & $56.8$ & $58.4\sd{2.0}$ & $\underline{58.1}\sd{2.5}$ & $\mathbf{52.9}\sd{1.3}$ & $59.5\sd{2.3}$ & $+$2\% \\
 & 50 & $569$  & $543\sd{14}$ & $477\sd{38}$ & $\underline{437}\sd{27}$ & $\mathbf{386}\sd{23}$ & $-$29\% \\
\midrule
\multirow{3}{*}{$\boldsymbol{\omega}$ [$^\circ$/s]}
 & 1  & $4.56$ & $5.27\sd{0.13}$ & $5.15\sd{0.12}$ & $\underline{4.93}\sd{0.03}$ & $\mathbf{4.84}\sd{0.12}$ & $-$8\% \\
 & 10 & $20.6$ & $28.7\sd{1.2}$ & $24.2\sd{0.8}$ & $\underline{22.7}\sd{0.4}$ & $\mathbf{21.3}\sd{1.2}$ & $-$26\% \\
 & 50 & $50.3$ & $36.9\sd{0.8}$ & $34.3\sd{1.2}$ & $\underline{32.2}\sd{1.8}$ & $\mathbf{30.9}\sd{1.3}$ & $-$16\% \\
\bottomrule
\end{tabular}
\end{table}

\paragraph{Results.}  Table \ref{tab:quad_mae} summarizes the results.  Reduction alone performs comparably to full-state learning.  Its benefit is invariance to position and heading, which we examine in Section \ref{sec:invariance}.  The true performance gains over the baseline model come from exploiting morphological symmetry.  Both data augmentation (Quot+Aug) and strict enforcement (Quot+Sym) improve on Full-State in nearly every quantity and horizon. Exact enforcement is best overall, especially for rotational dynamics, improving on the learned baseline by up to a third in attitude, and up to a quarter in angular velocity.  At $h = 10$, it matches the analytic model in attitude (1.18 vs.\ 1.17$^\circ$), while every other learned model is more than 50\% worse. Augmentation is most accurate in position (see below).

\begin{figure}[ht]
\centering
\includegraphics{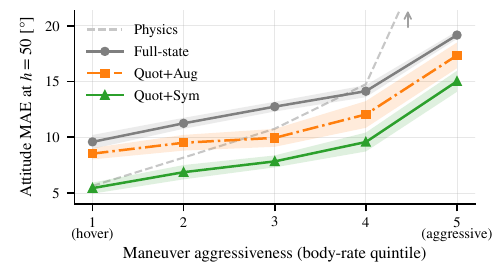}
\caption{Attitude MAE at $h = 50$ on the Melon test windows, binned by
maneuver aggressiveness (quintiles of mean body-rate magnitude). Mean
$\pm$ std over 5 seeds. The analytic model is accurate near hover but
degrades in aggressive flight. Exact symmetry is most accurate.}
\label{fig:quad_regimes}
\end{figure}

\paragraph{Where symmetry helps.}
\label{sec:quad_where_symmetry_helps}
To see where the gains from morphological symmetry come from, we bin the
test windows by maneuver aggressiveness, measured by the magnitude of the
body rates (Fig.~\ref{fig:quad_regimes}). As expected, the analytic model
is accurate near hover but degrades quickly in aggressive maneuvers, where
unmodeled effects grow. The unconstrained baseline is less accurate than physics in all but the most aggressive maneuvers, so its overall gain comes almost entirely from those few cases.
This suggests that, left unconstrained, the model fits asymmetries that
are not present in the robot's dynamics. Exact symmetry removes this
trade-off, matching physics near hover and outperforming every model in
attitude across all levels of aggressiveness. It does, however, trail
augmentation in position and short-horizon velocity (Table~\ref{tab:quad_mae}), consistent with small real asymmetries, such as differences in motor gain, that an exactly symmetric model cannot represent.

\subsection{Invariance to Position and Heading}
\label{sec:invariance}
In the experiments above, reduction to the quotient alone has a smaller effect than morphological symmetries, 
because the test logs cover the same region of the workspace as the
training data. Its main benefit appears when the robot operates somewhere
new. We simulate this by translating each test log by 5\,m in $x$ and $y$,
or rotating it by $90^\circ$, and reevaluating the full-state models. On
the quadrotor, their position error at $h = 50$ grows from 107 to 347\,mm
under translation and to 876\,mm under rotation. On the ground robot,
position error at 30\,s grows from 151 to 2333\,mm and to 771\,mm. The
quotient models are unaffected by construction. Avoiding this shift with a
world-frame model would require training data from everywhere the robot
might operate, which is impractical for most mobile robots. Environmental
effects, such as ground effect or seams in the floor, could in principle
make the dynamics depend on position, but the quotient models match or
improve on the full-state models in distribution, suggesting such effects
are small here.
\section{Limitations}
\label{sec:limitations}

On the quadrotor, while exact symmetry substantially improves angular-rate prediction, the absolute error remains high for long-horizon planning and control.  This is a hard quantity to learn from real quadrotor data.  Recent benchmarks hold angular velocity constant in their analytic models, learned models struggle to improve on this \citep{Busetto26cep_nanodrone, Ullah26arxiv_nanobench}, and a fitted rotor model predicts torque worse than assuming none \citep{Bauersfeld21rss_neurobem}.  We attribute this in part to identifying the dynamics from closed-loop data, a well known difficulty in system identification \citep{Forssell99_automatica_closedloop}.  The onboard attitude controller runs faster than the data is logged, so recorded rotor speeds partly react to rotations rather than cause them.  In the IDSIA data, the torque implied by the rotor speeds opposes the current body rate on every axis, which is a signature of the underlying controller's feedback.  Future datasets could avoid this by logging the commands sent to the inner controller, such as thrust and body-rate setpoints, as we do  for the ground robot. 

\section{Conclusion}

To our knowledge, this is the first application of continuous spatial and discrete morphological symmetries together to learned quadrotor forward dynamics. On real flight data, it reduces attitude error by up to 37\% relative to the unconstrained learned baseline. We saw that even for low-dimensional robots in small arenas with carefully collected data, reduction to the quotient performed comparably to models conditioned on the world state, all while making the model invariant to global position and yaw by construction.  In addition, despite the fact that real robots are never perfectly symmetric, incorporating morphological symmetries provided substantial improvement over unconstrained models. This is particularly true for rotational quantities, with exact symmetry the most accurate overall.  Natural next steps are to use these models in closed-loop control, and to extend morphological symmetry to other platforms, such as fixed-wing aircraft, cars, and surface vessels.  Although every robot and dataset is different, our results suggest that at the scale of data usually available for real-world robots, introducing structure to models helps rather than hurts, adding evidence from real robots to what the geometric deep learning community has argued for years.  Code and data are available at \url{https://github.com/Antony-SS/learned-dynamics-and-symmetry}.

\subsection*{Generative AI Use}
Generative AI tools were used to assist with literature search and editing the manuscript, as well as extensive coding assistance. The authors reviewed and verified all AI-assisted content and take responsibility for the final content.

\bibliography{refs}

\appendix
\renewcommand{\thetable}{S\arabic{table}}
\setcounter{table}{0}

\section{Supplementary Results}
\label{sec:supp}

\begin{table}[h]
\centering
\caption{Position MAE of the full-state models on translated or rotated
test logs (quadrotor: $h = 50$; ground robot: 30\,s). Mean $\pm$ std over
5 seeds. Quotient models are unaffected by construction.}
\label{tab:invariance}
\small
\begin{tabular}{l c c c}
\toprule
 & Original & $+5$\,m & $90^\circ$ \\
\midrule
Quadrotor [mm]    & $107\sd{2}$  & $347\sd{153}$  & $876\sd{317}$ \\
Ground robot [mm] & $151\sd{22}$ & $2333\sd{714}$ & $771\sd{206}$ \\
\bottomrule
\end{tabular}
\end{table}

\end{document}